\documentclass[conference]{ieeeconf}
\usepackage{amsmath,amsfonts}

\usepackage{algorithmic}
\usepackage{algorithm}
\usepackage{array}
\usepackage[caption=false,font=normalsize,labelfont=sf,textfont=sf]{subfig}
\usepackage{textcomp}
\usepackage{stfloats}
\usepackage{url}
\usepackage{verbatim}
\usepackage{graphicx}
\usepackage{cite}
\usepackage{balance}
\usepackage{float}
\usepackage[colorlinks=true,
            citecolor=blue,
            linkcolor=blue,
            urlcolor=blue]{hyperref}
\IEEEoverridecommandlockouts
\usepackage{orcidlink}

\begin{document}

\title{Object-Centric Tactile Sensing for Human-to-Robot Grasp Interaction}

\author{Yatao Leng\orcidlink{0009-0008-2239-270X}, Yitao Zhang\orcidlink{0009-0001-0132-3552}, Jingtong Zhang\orcidlink{0009-0007-3507-165X}, Xiyan Huang\orcidlink{0009-0007-5469-8298},\\ Feiyu Zhao\orcidlink{0009-0006-6444-9896} and Chenxi Xiao\orcidlink{0000-0002-7819-9633}
\thanks{This work involved human subjects  in its research. Approval of all ethical and experimental procedures and protocols was granted by ShanghaiTech University. This work was supported by Natural Science Foundation of Shanghai under Grant 25ZR1402370, and partially by Key Laboratory of Intelligent Perception and Human-Machine Collaboration (ShanghaiTech University), Ministry of Education.}
\thanks{Yatao Leng, Yitao Zhang, Xiyan Huang, Feiyu Zhao and Chenxi Xiao are with the School of Information Science and Technology at ShanghaiTech University, Shanghai 201210, China, Email:\{lyt, zhangyt2025, huangxy22023, zhaofy12024, xiaochx\}@shanghaitech.edu.cn}
\thanks{Jingtong Zhang is a graduate student with the College of Design and Engineering at National University of Singapore, Singapore, 119077, Email:zhangjingtong01@u.nus.edu}
\thanks{Corresponding author: Chenxi Xiao}}

\maketitle
\begin{figure*}[t]
    \includegraphics[width=0.95\textwidth]{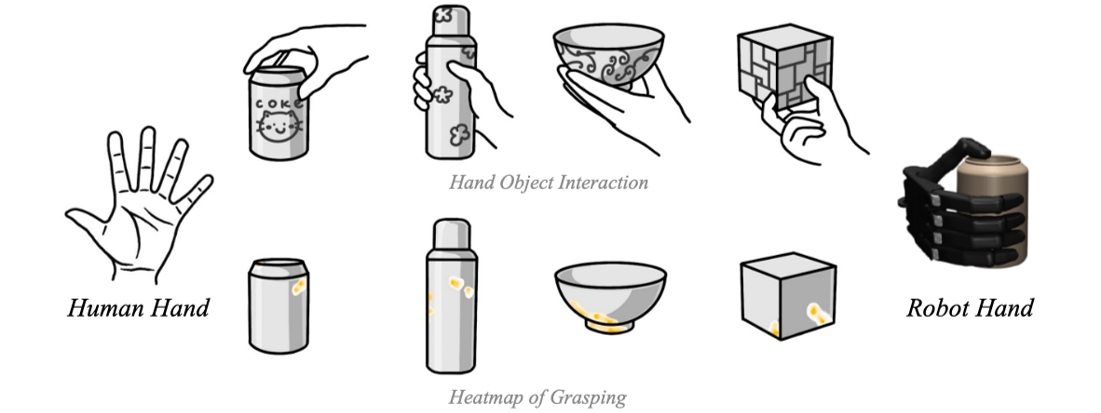}
    \caption{Smart Tangible Objects for understanding human grasps, and retargeting grasp poses to robotic hands using collected grasp heatmaps.}
    \label{fig:teaser}
\end{figure*}
\begin{abstract}
Embedding tactile sensing into everyday objects enables the capture of rich hand–object interactions without constraining natural human motion or suffering from the occlusion limitations of vision-based systems. In this paper, we present Smart Tangible Objects (STOs), everyday artifacts instrumented with highly conformable, textile-based piezoresistive tactile skins that provide high-resolution spatiotemporal pressure maps over their surfaces. We first characterize the sensing performance of the proposed interface and then conduct a human study using five representative object geometries to investigate how object shape influences grasp strategies, finger contributions, and contact-pressure distributions. The results reveal distinct fingertip contact patterns during precision grasps and more distributed pressure profiles when palm support is involved.
Building on these observations, we use the measured tactile maps as human contact priors and develop a contact-map-guided, optimization-based framework for one-shot cross-embodiment grasp retargeting. The current robot study is a simulation-validated feasibility demonstration: fingertip targets are manually selected from the tactile maps, and the results are assessed through generated Shadow Hand configurations rather than physical-robot success trials. Together, these results establish object-centric tactile sensing as a practical framework for studying natural grasping behavior and provide a clearly scoped foundation for future automated and physical transfer.
\end{abstract}

\section{Introduction}
Human-object interaction  is a fundamental aspect of daily life, encompassing activities from routine tasks to highly skilled manipulations~\cite{Hand-objectinteraction,humanhandprobes}. Digitally modeling these complex behaviors and their underlying physical and cognitive processes is a long-standing challenge in robotics and human factors~\cite{10017298}. While early research relied on descriptive, manual taxonomies~\cite{Meta-Analysis,akalin2023taxonomy}, the computer vision and AI communities have recently pursued data-driven approaches to interpret human intention~\cite{ACM_MM_hoi} and replicate human motion~\cite{xiaolong2021hand}. To build truly adaptive, collaborative systems, understanding fine-grained human intent through multimodal cues has become a central pursuit in human-robot interaction ~\cite{chen2022real}.

Hand-object interaction is fundamentally governed by physical contact forces that dictate the dynamics of the manipulated object~\cite{zimmerman2014gentle}. While vision offers geometric context, tactile sensing serves as a critical complement by providing direct feedback on pressure, texture, and cognitive cues essential for interpreting user intent~\cite{Navarro2021,Touchproprioceptive,Cutaneous/Tactile}. Capturing such high-fidelity tactile data is therefore a prerequisite for modeling and replicating human-like manipulation in robotic systems. However, existing data acquisition methods face significant trade-offs: optical systems suffer from severe hand-object occlusion and high computational overhead while failing to provide distributed pressure measurements~\cite{GelSight,9DTact,Chen2020}; conversely, wearable sensor gloves, though bypassing occlusion, physically restrict natural hand motion and tactile feedback, thereby compromising the fidelity of the captured interaction~\cite{MITlearningGlove,FitsLikeaFlex-Glove,11010907}.

To address these limitations, we introduce the Smart Tangible Object (STO) interface, an object-centric data acquisition approach that embeds flexible, sensorized skins directly onto everyday items. By instrumenting the object rather than the hand, STOs capture high-resolution contact location and pressure during natural, unencumbered hand-object interactions. Unlike prior tangible devices restricted to localized regions like buttons or handles~\cite{HaptiCoil,SensoronHandle}, our STOs extend tactile sensing across the majority of the object's surface. Utilizing these captured contact maps, we further develop an optimization-based framework to transfer human grasping strategies to robotic hands, generating cross-embodiment configurations consistent with observed human interaction patterns.

To sum up, our paper presents the following contributions:
\begin{enumerate}
    \item The design and fabrication of Smart Tangible Objects (STOs) capable of capturing spatially distributed tactile pressure over conformable, non-flat object surfaces.
    \item A within-subject measurement protocol for visualizing and quantitatively summarizing human grasp contact patterns and normalized finger pressure distributions.
    \item A contact-map-guided, optimization-based prototype for transferring selected human contact priors to a multi-fingered robotic hand in simulation.
\end{enumerate}

\section{Related Work}

\subsection{Modeling and Sensing Hand-Object Interaction}
Early hand–object interaction (HOI) research established foundational taxonomies of human grasps. For instance, Feix et al.~\cite{FeixGrasp} introduced a comprehensive taxonomy classifying static grasps based on functional intent and opposition type, while subsequent studies proved that human grasp patterns are highly task-specific~\cite{Classifying, sartori2011objects}. In recent years, researchers have extensively leveraged these taxonomies for vision-based grasp synthesis~\cite{chen2025dexonomy} and hand pose estimation~\cite{Hand_pose2019}. However, visual data-driven models inherently lack the physical force feedback essential for characterizing actual manipulation dynamics~\cite{wang2023physhoi}.

To capture dynamic interaction forces, traditional multimodal approaches have relied on RGB-D cameras~\cite{contactpose} and wearable data gloves~\cite{MITlearningGlove}. While optical systems provide robust geometric contexts, they suffer from severe hand-object occlusions and cannot measure contact pressure accurately. Conversely, wearable glove-based hardware captures tactile data but physically restricts human hand movement, alters natural tactile sensations, and compromises the naturalness of manipulation~\cite{Dytact}. Instrumenting the manipulated object directly with external tactile skins offers an elegant solution to these challenges, providing unencumbered, high-resolution extrinsic contact priors without affecting the human's natural grasping behavior.

\subsection{Tactile Perception and Human-Robot Collaboration}
Integrating tactile feedback is essential for dexterous robotic manipulation, yet deploying high-fidelity tactile skins directly onto robot bodies remains an engineering-intensive challenge~\cite{Human-LikeArtificialSkin}. Although flexible tactile sensors have been integrated into robot fingers and palms~\cite{tactilepalm-finger}, scaling these systems to whole-hand or whole-body coverage is hindered by non-planar geometries, complex wiring, and extensive hardware customization~\cite{robotsweater, Skin-OnInterfaces}. These challenges make tactile retrofitting costly and time-consuming, limiting rapid prototyping and exploratory studies on existing robotic platforms that lack native tactile sensing.

Simultaneously, human-robot collaboration (HRC) frameworks have increasingly relied on fusing multimodal cues, such as real-time tactile, gesture and speech commands~\cite{chen2022real}, to bridge human demonstration and robot execution. Our research addresses tactile perception and HRC from a distinct object-centric perspective. Instead of heavily customizing the robot's end-effector, we embed the tactile sensing capabilities directly into everyday objects. This smart tangible object interface alleviates robot-side hardware complexity by offloading tactile sensing to the manipulated objects. More importantly, it provides native cross-embodiment compatibility, extracting high-quality human grasp priors that can be  effectively retargeted to different multi-fingered robotic platforms.

\section{Method}
\subsection{Tactile Interaction Interface}
Creating sensorized skins for STOs' surfaces requires materials with high conformability. Therefore, this section outlines the design considerations and fabrication process for flexible, textile-based sensors designed for integration with object surfaces.
\begin{figure}[ht] 
    \centering
    \includegraphics[width=0.8\linewidth]{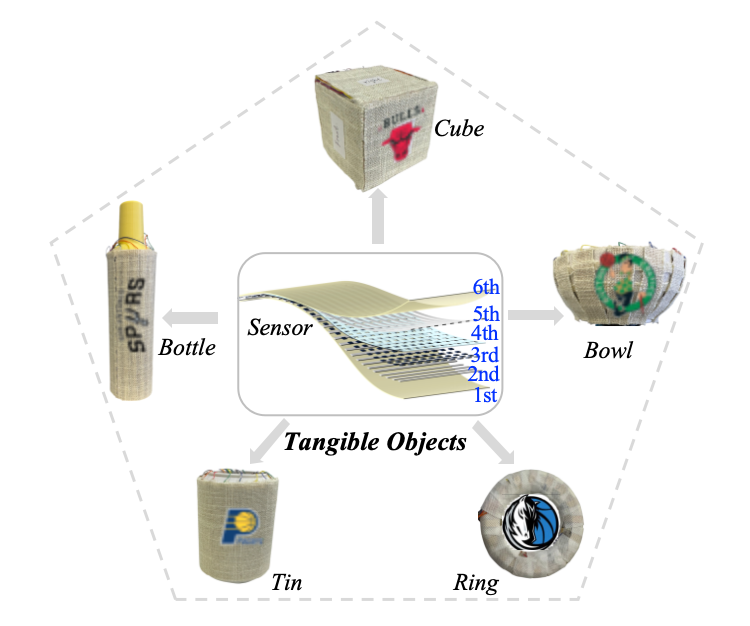}  
    \caption{Architecture of the six-layer flexible tactile sensor (center) integrated onto five different tangible objects.}
    \label{smart object}
\end{figure}

The smart object’s skin is fabricated using a textile-based approach. The procedure mainly follows our previous work \cite{TLS}. Our main advancement in this paper is enabling the fabrication of conformable sensor arrays tailored to non-flat object geometries. The proposed sensor consists of the following six layers from the bottom to the top:

\begin{itemize}
    \item \textbf {\textit{Textile Base}} (1st Layer): A fabric substrate that serves as the flexible foundation.

    \item \textbf {\textit{Bottom Conductive Layer}} (2nd Layer): Consists of the bottom electrodes and signal routing traces.

    \item \textbf {\textit{Tactile Sensing Taxel}} (3rd Layer): A piezoresistive ink that enables pressure sensing by changing its resistance under applied force.

    \item \textbf {\textit{Insulating Mesh Layer}} (4th Layer): An insulating material, separating the top and bottom electrodes when no pressure is applied.

    \item \textbf {\textit{Top Conductive Layer}} (5th Layer): Forms the top electrode, aligned with the bottom traces through the mesh structure.

    \item \textbf {\textit{Top Textile}} (6th Layer): An additional textile substrate for mechanical protection of the sensor components.

\end{itemize}

\subsection{Robot Grasping from Human Touch}

To generate grasp poses guided by the STO-derived pressure maps, we formulate the robot hand motion as a multi-objective optimization problem solved in task space. The objective is to reach the manually annotated target contact regions derived from human pressure maps while simultaneously ensuring collision safety, maintaining joint feasibility, and improving grasp conformity around the object. This section provides a complete procedural description of the computation, including the error terms, Jacobian construction, task stacking, and the final damped least-squares solution.

Four types of task objectives are considered: (1) fingertip alignment, (2) collision avoidance, (3) joint-limit avoidance, and (4) grasp conformity. Each task is expressed as an error vector and an associated Jacobian that maps joint velocities to task-space velocities.

For each fingertip control frame $i$, the desired objective is to reach the human-annotated target position $\mathbf{p}_{\text{target},i}$. The alignment error is
\begin{equation}
   \mathbf{e}_{\text{tip},i}
= \mathbf{p}_{\text{target},i} - \mathrm{FK}(\mathbf{q},\text{frame}_i) 
\end{equation}

where $\mathrm{FK}(\mathbf{q},\text{frame}_i)$ computes the current fingertip position from the joint configuration $\mathbf{q}$.  
The geometric Jacobian $\mathbf{J}_{\text{tip},i}$ relates joint velocities to the fingertip spatial velocity:
\begin{equation}
\dot{\mathbf{x}}_{\text{tip},i} = \mathbf{J}_{\text{tip},i}\,\dot{\mathbf{q}}
\end{equation}

To prevent the hand from penetrating the object surface, a repulsive vector is generated whenever the distance $d$ between a control point and the object falls below a threshold $d_{\text{threshold}}$. The error term is
\begin{equation}
\mathbf{e}_{\text{avoid}} =
\begin{cases}
k_r (d_{\text{safe}} - d)\,\mathbf{n}, & d < d_{\text{threshold}}\\
\mathbf{0}, & \text{otherwise}
\end{cases}
\end{equation}
where $\mathbf{n}$ is the outward-pointing surface normal. The Jacobian $\mathbf{J}_{\text{avoid}}$ corresponds to the geometric Jacobian of the collision control point.

To ensure joint feasibility and prevent saturation of mechanical limits, we introduce a scalar error for each monitored joint $j$:
\begin{equation}
e_{\text{limit}, j} =
\begin{cases}
(q_{j,\text{lower}}+\delta) - q_j, & q_j < q_{j,\text{lower}}+\delta \\
(q_{j,\text{upper}}-\delta) - q_j, & q_j > q_{j,\text{upper}}-\delta \\
0, & \text{otherwise}
\end{cases}
\end{equation}
The associated Jacobian $\mathbf{J}_{\text{limit},j}$ is a row vector with a single nonzero entry at index $j$, ensuring the correction directly influences only the corresponding joint.

To encourage the hand links to wrap around the object, we attract surface points on the hand toward the object's surface. For each wrapping point $k$, the error is defined as
\begin{equation}
\mathbf{e}_{\text{wrap},k}
= (d_{\text{nearest},k} - d_{\text{desired},k})(-\mathbf{n})
\end{equation}
where $d_{\text{nearest},k}$ is the current distance to the closest point on the object and $d_{\text{desired},k}$ is a small target distance. The Jacobian $\mathbf{J}_{\text{wrap},k}$ is the geometric Jacobian of the wrapping control frame.

Each task is assigned a weight to control its contribution to the overall optimization: $w_{\text{tip}},\;
w_{\text{avoid}},\;
w_{\text{limit}},\;
w_{\text{wrap}}.$ The weighted Jacobians are stacked vertically to form
\begin{equation}
\mathbf{J}_{\text{stack}} =
\begin{bmatrix}
\mathbf{J}_{\text{tip},1} \\
\vdots \\
w_{\text{avoid}}\mathbf{J}_{\text{avoid}} \\
w_{\text{limit}}\mathbf{J}_{\text{limit},j} \\
w_{\text{wrap}}\mathbf{J}_{\text{wrap},k}
\end{bmatrix}
\end{equation}
and the task errors are stacked likewise:
\begin{equation}
\mathbf{e}_{\text{stack}} =
\begin{bmatrix}
\mathbf{e}_{\text{tip},1} \\
\vdots \\
w_{\text{avoid}}\mathbf{e}_{\text{avoid}} \\
w_{\text{limit}}\mathbf{e}_{\text{limit},j} \\
w_{\text{wrap}}\mathbf{e}_{\text{wrap},k}
\end{bmatrix}
\end{equation}

This stacked formulation enables all objectives to be solved simultaneously within a unified framework.

The desired joint displacement $\Delta\mathbf{q}$ is computed using a damped least-squares (DLS) solver, which provides numerical stability and avoids singular configurations:
\begin{equation}
\Delta\mathbf{q} =
(\mathbf{J}_{\text{stack}}^{T}\mathbf{J}_{\text{stack}} + \lambda\mathbf{I})^{-1}
\mathbf{J}_{\text{stack}}^{T}\mathbf{e}_{\text{stack}} \cdot \Delta t.
\end{equation}
Here, $\lambda$ is a small damping factor, $\mathbf{I}$ is the identity matrix, and $\Delta t$ is the integration step size. The expression finds the joint motion that best reduces all task-space errors in a least-squares sense while maintaining numerical robustness.

The joint configuration is updated as
\begin{equation}
\mathbf{q} \leftarrow \mathbf{q} + \Delta\mathbf{q}
\end{equation}
followed by enforcing joint bounds and velocity limits.  The procedure is repeated until convergence or until the maximum number of iterations is reached, yielding configurations that resemble human grasps while preserving the contact patterns extracted from the STO.

\section{Experiments}
\subsection{Sensor Performance }

\begin{figure}[ht]
\centering
\includegraphics[width=0.9\linewidth]{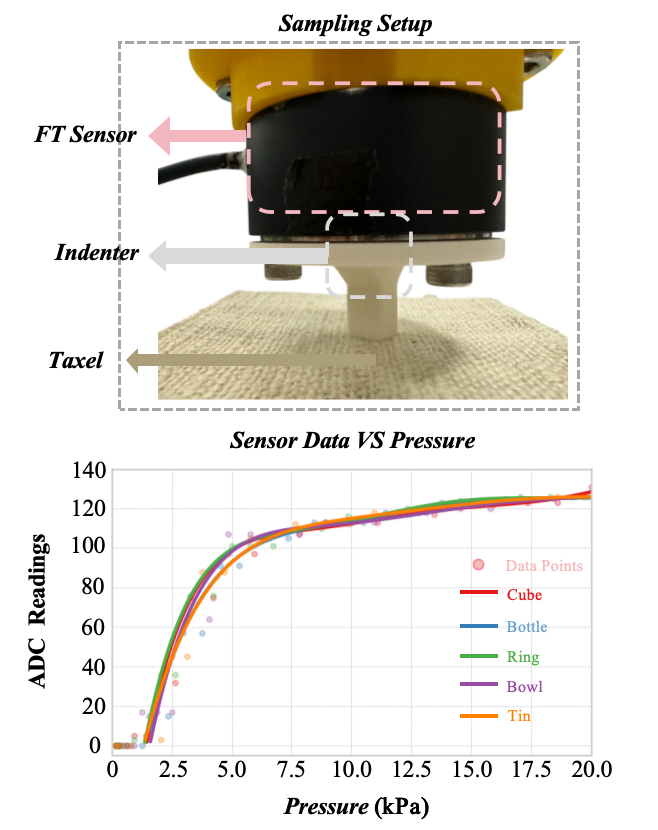}
\caption{Sensor characterization setup and response curve. A controlled force is applied to a taxel, and the ADC readings from the sensor are plotted against the indented pressure. The resulting response curve shows an approximate resolution of 0.05 kPa/LSB (below 5 kPa), and demonstrates consistent sensitivity across multiple STOs.}
\label{tab: sensor}
\end{figure}

To evaluate the sensor’s sensitivity and consistency across different STOs, we conducted experimental characterization of the fabric-based tactile sensor. A force/torque sensor ($\gamma$45, Decent Inc.) was mounted on the end effector of an X-Arm 6 robot, and a square indenter with a side length of 8.0 mm was attached to it, as shown in Fig.~\ref{tab: sensor}. During each test, force was gradually applied to the STO taxels on different flat or curved surfaces, increasing the equivalent pressure from 0 to 20 kPa. Simultaneously, the sensor’s 8-bit digital output (ranging from 0 to 255) was recorded.

The experimental results show that the sensor readings exhibit an approximately linear relationship with the applied pressure from 1.5 to 5 kPa, which represents the main working range of the sensor. Within this range, the resolution is about 0.05 kPa/LSB, sufficient for characterizing most hand–object contact events. Nonlinearity becomes significant beyond 5 kPa, with saturation effects appearing at and beyond 10 kPa. Furthermore, all response curves align closely, demonstrating that different STOs yield consistent sensor responses and indicating high-fidelity contact pressure sensing.

\subsection{Human Grasping Pattern and Heatmap Visualization}

\textbf{\textit{User Study Protocol.}} We recruited 12 healthy, right-handed participants (8 males, 4 females; age: $22.91 \pm 1.83$) under approved ethical protocols (ShanghaiTech University Review Board: Q2025-016). Participants first freely interacted with all five STOs to capture natural grasp heatmaps. Furthermore, as prior studies indicate that five-finger precision grasps are predominantly used for handling cylindrical and square-pillar shapes~\cite{Commonpatterns}, we specifically selected the bottle and cube for controlled quantitative analysis. Participants were instructed to perform a standardized five-fingertip grasp on these two STOs, maintaining marker-guided contact points for 5 seconds. All participants reported no adverse effects or discomfort during the study.

\begin{figure}[ht] 
    \centering
    \includegraphics[width=1\linewidth]{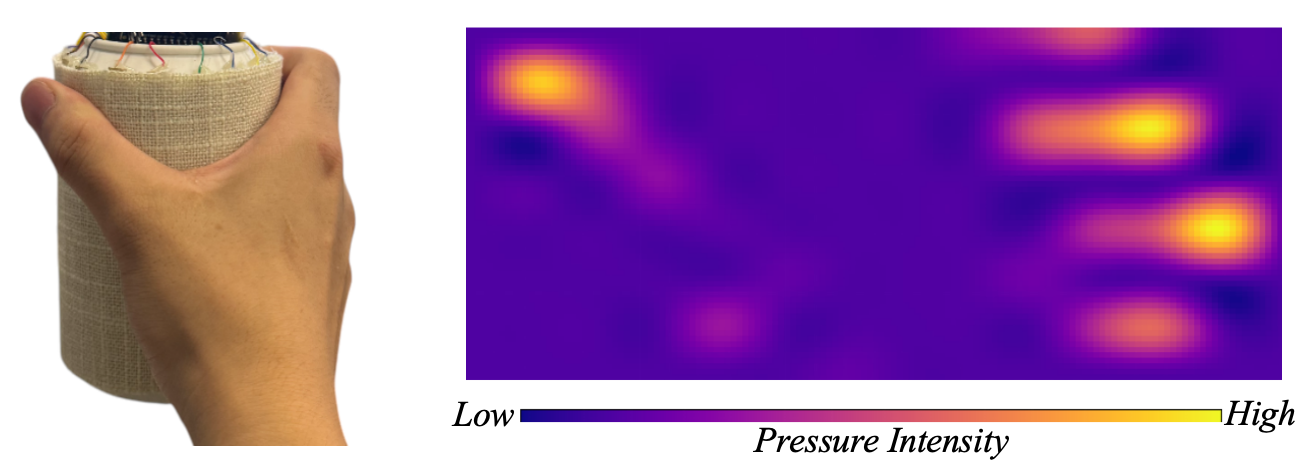} 
    \caption{Representative visualization of contact pressure distribution during human grasping. Bicubic interpolation\cite{keys1981cubic} is applied to reconstruct the continuous tactile map from discrete taxel readings.}
    \label{Grasping-Vis}
\end{figure}

\begin{figure}[ht] 
    \centering
    \includegraphics[width=1\linewidth]{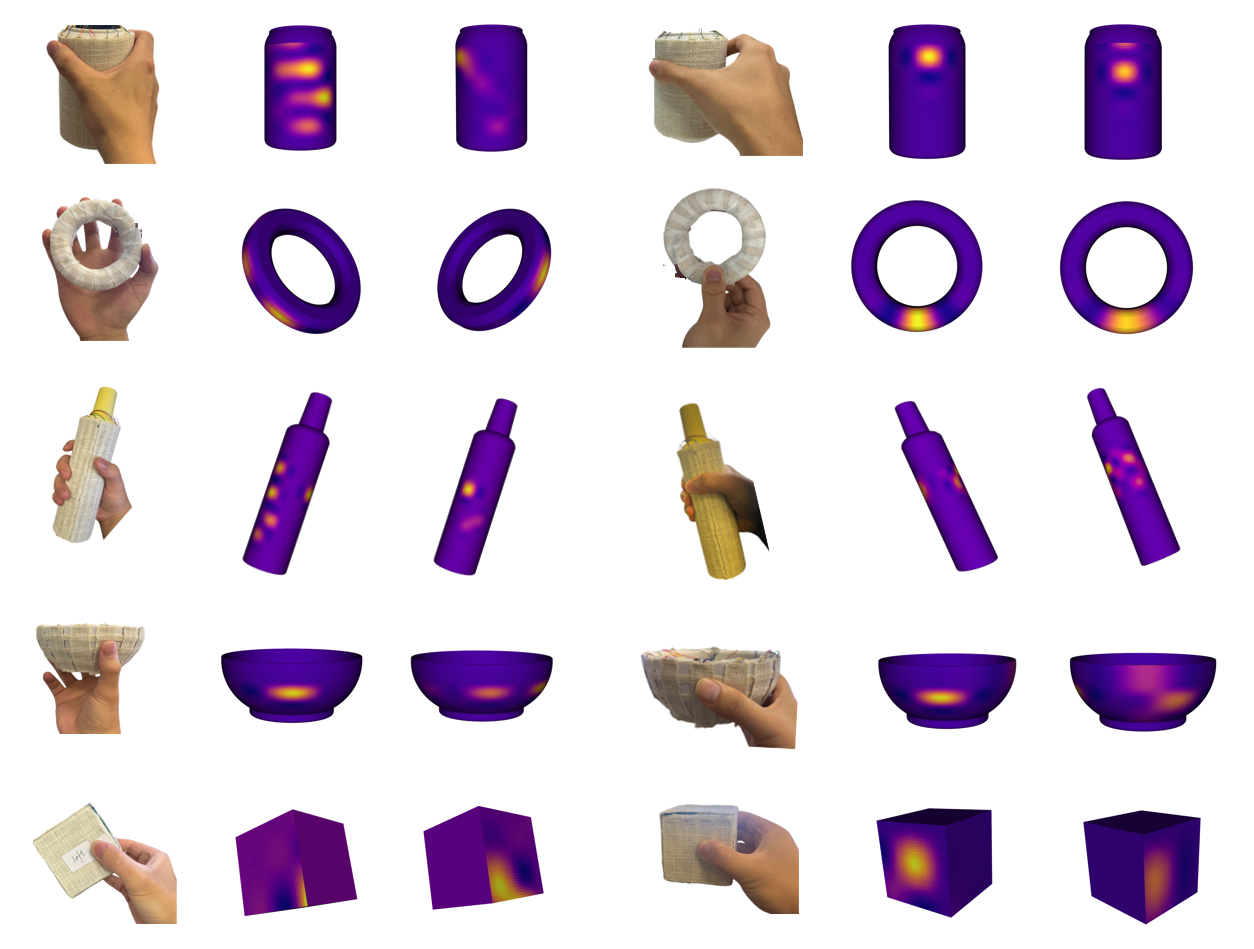} 
    \caption{Detected hand contact pressure map using STOs. Orange regions indicate high pressure intensity, while purple regions indicate low pressure intensity.}
    \label{humanhand}
\end{figure}

\textbf{\textit{Results and Analysis.}} Fig.~\ref{Grasping-Vis} presents the grasp heatmap on the tin, where the unwrapped pressure map clearly reveals the spatial distribution of human contact. Distinct high-pressure regions are consistently observed at the thumb and opposing fingers, indicating balanced opposition during grasping. Fig.~\ref{humanhand} further visualizes the pressure maps collected from all five STOs under natural interaction. Different object geometries lead to distinct contact patterns. Slender objects such as the bottle and can exhibit localized high-pressure regions associated with precision grasps, whereas larger objects including the bowl and cube produce more distributed contact areas, reflecting increased palm involvement and multi-finger support.

These observations are further supported by the quantitative results in Table~\ref{tab:pressure_distribution}. Overall, the thumb contributes the largest normalized contact intensity ($0.296 \pm 0.078$), followed by the middle finger ($0.259 \pm 0.079$), while the ring, index, and little fingers play secondary supporting roles. This trend is observed in both controlled object conditions, although the cube exhibits a more balanced distribution than the bottle. The table reports descriptive means and standard deviations across participants; no inferential claim is made that the two object conditions or the five fingers differ significantly in a broader population. The results therefore support the narrower conclusion that the tested STOs resolve geometry-dependent contact patterns and provide normalized tactile priors for downstream grasp retargeting.

\begin{table*}[t] 
\centering
\caption{Normalized Five-Finger Pressure Distribution Across Participants (Mean $\pm$ SD)}
\label{tab:pressure_distribution}
\renewcommand{\arraystretch}{1.3} 
\begin{tabular*}{\textwidth}{@{\extracolsep{\fill}} l c c c c c }
\hline\hline
\textbf{Object} & \textbf{Thumb} & \textbf{Index} & \textbf{Middle} & \textbf{Ring} & \textbf{Little} \\
\hline
\textbf{Bottle}  & 0.337 $\pm$ 0.085 & 0.117 $\pm$ 0.089 & 0.306 $\pm$ 0.082 & 0.148 $\pm$ 0.071 & 0.092 $\pm$ 0.062 \\
\textbf{Cube}    & 0.255 $\pm$ 0.041 & 0.140 $\pm$ 0.045 & 0.213 $\pm$ 0.042 & 0.268 $\pm$ 0.052 & 0.125 $\pm$ 0.053 \\
\hline
\textbf{Overall} & \textbf{0.296 $\pm$ 0.078} & \textbf{0.128 $\pm$ 0.070} & \textbf{0.259 $\pm$ 0.079} & \textbf{0.208 $\pm$ 0.086} & \textbf{0.108 $\pm$ 0.059} \\
\hline\hline
\end{tabular*}
\end{table*}

\subsection{Cross-Embodiment Grasping}

To assess whether the object-surface representation can be used across embodiments, we perform a simulation-based grasp-retargeting study with a Shadow Hand. A MeshCat-based visualization environment is constructed by integrating the Shadow Hand model with Pinocchio dynamics \cite{Carpentier2019Pinocchio}. Representative fingertip contact locations are manually selected on the STO-generated contact maps and supplied as targets to the optimization-based planner. The planner then produces Shadow Hand configurations subject to the stated fingertip alignment, collision-avoidance, joint-limit, and wrapping objectives. This protocol tests whether selected human contact priors can be realized by a different kinematic embodiment.

\begin{figure}[ht] 
    \centering
    \includegraphics[width=1\linewidth]{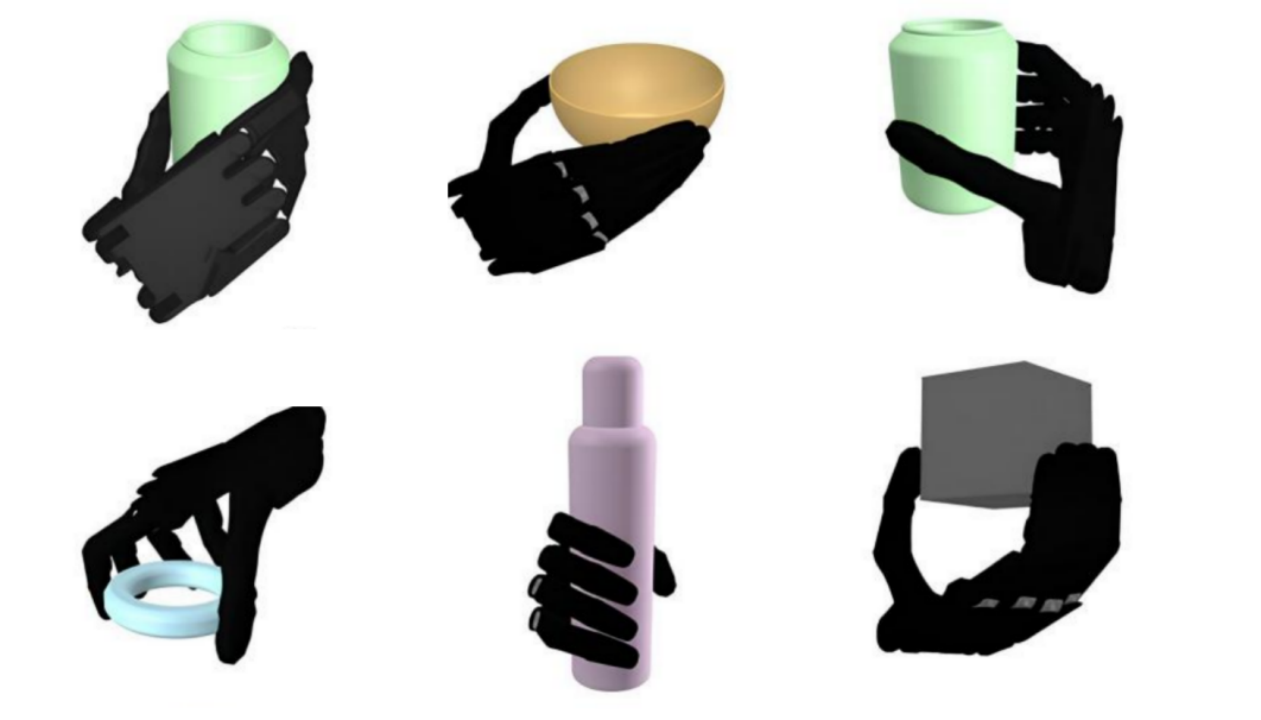} 
    \caption{Robot grasping poses for STOs generated by aligning with the human hand’s contact map.}
    \label{result: ShadowHand-grasping}
\end{figure}
\begin{figure}[ht] 
    \centering
    \includegraphics[width=1\linewidth]{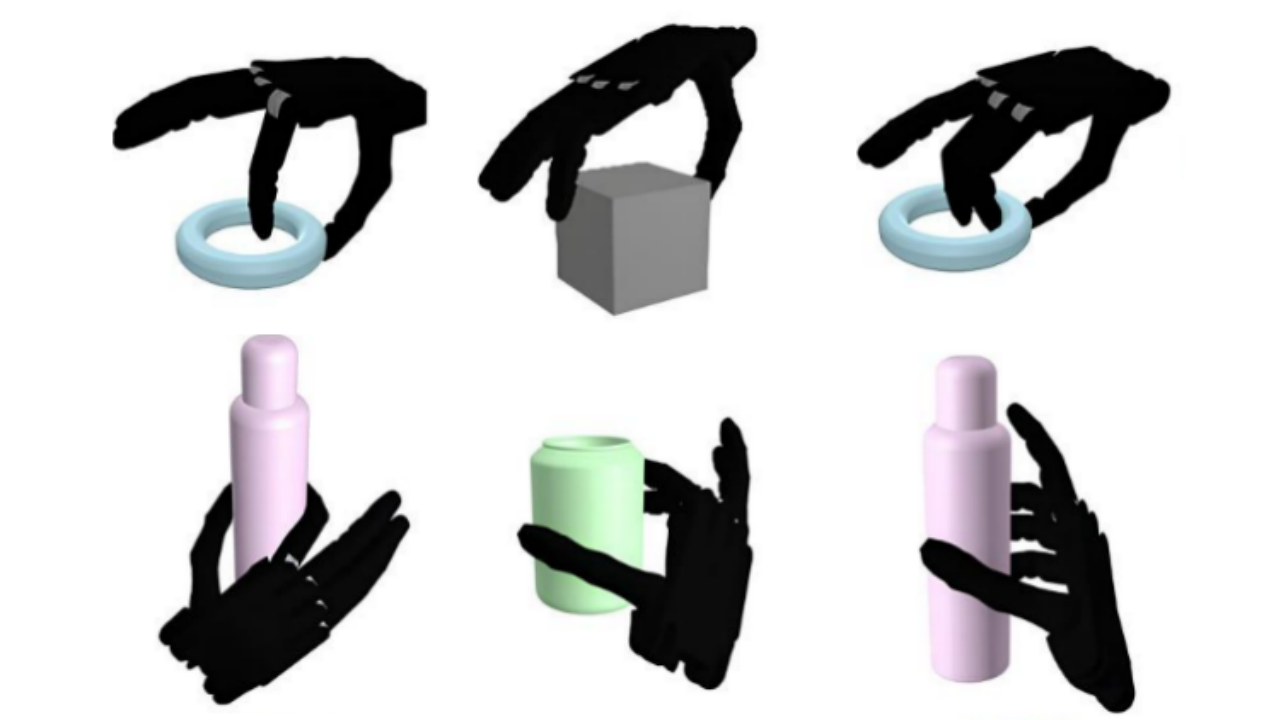} 
    \caption{Robot pinching poses for STOs generated by aligning with the human hand’s contact map.}
    \label{result: ShadowHand-pinching}
\end{figure}

As shown in Figs.~\ref{result: ShadowHand-grasping} and \ref{result: ShadowHand-pinching}, the planned grasps successfully cover a diverse set of everyday objects with different geometries, including cylinders, bowls, rings, and cuboids. The retargeted Shadow Hand reproduces a variety of functional grasp types, including full-hand grasps, multi-finger pinches, and lateral grasps, while producing visually plausible, collision-constrained object–hand configurations. These results demonstrate that the proposed contact-map-guided retargeting framework can effectively retarget human-inspired grasp configurations to a simulated multi-fingered robotic hand across different object categories.

\section{Conclusion}
This paper presented Smart Tangible Objects (STOs), an object-centric framework for capturing spatial contact pressure during relatively natural hand--object interaction. The textile skins and five-object study show how object-surface tactile maps can expose geometry-dependent human grasp patterns, while the controlled bottle and cube measurements provide descriptive normalized finger-pressure profiles. We further demonstrated, in simulation, that manually selected contact priors from these maps can guide a multi-fingered Shadow Hand through an optimization-based cross-embodiment retargeting procedure.
Despite these promising results, several limitations remain to be addressed in future work. First, our current evaluation is restricted to a limited set of representative object geometries; scaling the conformable sensor fabrication to more complex, arbitrary 3D shapes remains a major challenge. Second, the grasp retargeting framework has only been validated in simulation. Future efforts will focus on deploying this system on physical multi-fingered robotic hands to evaluate its performance under real-world physical dynamics. Additionally, we plan to transition from manual contact-point annotation to an automated mapping pipeline. Overall, this research establishes a practical pathway toward understanding and replicating dexterous manipulation, bridging the gap between human demonstration and robotic execution.

\balance
\bibliographystyle{IEEEtran}
\bibliography{reference}

\end{document}